\documentclass[11pt]{article}
\usepackage[letterpaper,left=0.95in,right=0.95in,top=0.80in,bottom=0.83in]{geometry}
\usepackage[T1]{fontenc}
\usepackage{lmodern,amsmath,amssymb,booktabs,microtype,xcolor}
\usepackage[numbers,sort&compress]{natbib}
\usepackage[pdfusetitle,colorlinks=true,allcolors=teal!65!black]{hyperref}
\newcommand{\R}{\mathbb R}

\newcommand{\old}{\mathrm{old}}
\newcommand{\fresh}{\mathrm{grad}}
\title{Correcting AdamW Momentum with Feed-Forward Output Displacements}
\author{Yuehu Gong}
\begin{document}
\makeatletter
\begin{center}
\parbox{0.87\linewidth}{\centering\LARGE\bfseries\@title}\par
\vspace{0.2em}
{\large\bfseries \@author}\\[2pt]
{\small School of Data Science, Fudan University, Shanghai, China
\quad\texttt{26210980150@m.fudan.edu.cn}}
\end{center}
\makeatother

\begin{abstract}\noindent
The input and output projections of a feed-forward network maintain separate momentum buffers, yet their proposed updates move the same output. If one buffer already supplies part of a desired output change, how much should the other supply? We formulate this question as a squared error between the joint output displacement and a step along the negative output gradient. Linearizing the network gives two momentum updates driven by the same residual. We then develop an AdamW variant that evaluates the finite displacement proposed by both buffers and uses the resulting gradient correction in both first moments. After validation tuning, we compare this variant with AdamW and per-matrix activation-keyed momentum on FineWeb-Edu at 28,800 training steps. At 97.8M parameters, test perplexity is 46.207 for the joint variant, 47.518 for AdamW and 46.864 for per-matrix AK. The paired interval favors the joint variant over AdamW and spans zero against activation-keyed momentum. At 9.0M, the two corrections give similar perplexities.
\end{abstract}

\section{What should two momentum buffers predict?}
AdamW scales each parameter update using its own second moment \cite{adamw}. Muon couples the entries of a weight matrix by orthogonalizing its update \cite{liu2025muonscalablellmtraining}. This raises a question about the unit of optimization. What would momentum look like if we grouped the two weight matrices that produce a single feed-forward output?

In a feed-forward network $y=W_d\phi(W_ux)$, the input projection $W_u$ chooses which hidden features respond to $x$, and the output projection $W_d$ combines those features. A parameter update can therefore move $y$ in two ways. It can change a feature's activation, or it can change what that feature contributes to the output. Both changes are vectors in the same output space. If momentum in $W_d$ already proposes most of the desired change, asking momentum in $W_u$ to account for the entire change would count part of it twice.

Backpropagation already uses $W_d$ to compute the current gradient for $W_u$. Our question concerns the next optimizer step, when \emph{both accumulated buffers} propose moving their respective weights. We use the output gradient $\delta=\partial L/\partial y$ to specify a desired local displacement and ask how much of it the two buffers supply together. Holding the model weights fixed while answering this question gives a least-squares problem in the momentum buffers.

\paragraph{The single-matrix case.}
For $y=Wx$, the task gradient is $G=\delta x^\top$. A step $W^+=W-\eta M$ moves $y$ by $-\eta Mx$. To approximate $-\eta\delta$, activation-keyed momentum (AK) \cite{ak} fits $Mx$ to $\delta$. With ridge coefficient $\kappa$ and inner learning rate $\gamma$, one step on the regularized squared error gives
\begin{equation}
 M^+=(1-\gamma\kappa)M+\gamma(\delta-Mx)x^\top .
 \label{eq:ak}
\end{equation}
The residual $\delta-Mx$ measures what the old momentum still needs to supply on this input. For an FFN, the corresponding prediction must account for both projections. This choice connects target-based surrogate optimization \cite{sso} and neuron-space gradient descent \cite{foof} to the specific question of how two FFN momentum buffers should share an output target.

\newpage
\section{Deriving the two momentum updates}
Consider one token $x\in\R^d$, with $W_u\in\R^{m\times d}$, $W_d\in\R^{d\times m}$, and $y=W_d\phi(W_ux)\in\R^d$. For arbitrary trial steps $\Delta W_u,\Delta W_d$, the exact displacement is
\begin{equation}
 \Delta y=(W_d+\Delta W_d)\phi\big((W_u+\Delta W_u)x\big)-W_d\phi(W_ux).
 \label{eq:finite}
\end{equation}
The target displacement is $-\eta\delta$. We measure the squared distance to this target, $\tfrac12\|\Delta y+\eta\delta\|_2^2$, and average over tokens. Stacking the displacements as columns gives the corresponding squared Frobenius norm for a batch. Locally, $-\delta$ is the direction of steepest task-loss decrease for a fixed Euclidean displacement of $y$.

\paragraph{From output displacement to a loss on momentum.}
Write $\phi'(W_ux)$ for the Jacobian of the activation. For elementwise GELU it is diagonal, with entries given by the scalar GELU derivative. Expanding Eq.~\eqref{eq:finite} to first order in the two weight steps gives
\begin{equation}
 \Delta y \simeq
 \underbrace{\Delta W_d\,\phi(W_ux)}_{\text{change through the output weights}}
 +\underbrace{W_d\,\phi'(W_ux)(\Delta W_u x)}_{\text{change through the hidden features}} .
 \label{eq:tangent}
\end{equation}
Substitute $\Delta W_d=-\eta M_d$ and $\Delta W_u=-\eta M_u$. Dividing the squared error by $\eta^2$ and adding the same quadratic penalty as in Eq.~\eqref{eq:ak} yields
\begin{equation}
 \begin{split}
 J(M_u,M_d)
 &=\tfrac12\big\|\delta-M_d\phi(W_ux)-W_d\phi'(W_ux)M_ux\big\|_2^2\\
 &\quad+\tfrac{\kappa}{2}\big(\|M_u\|_F^2+\|M_d\|_F^2\big).
 \end{split}
 \label{eq:mse}
\end{equation}
The weights, input and output gradient are fixed in this differentiation. Each buffer enters the residual linearly.

\paragraph{One gradient step on each buffer.}
To see where the two gradients come from, vary the buffers by $\mathrm dM_u,\mathrm dM_d$. The differential of the data term in Eq.~\eqref{eq:mse} is
\begin{equation*}
\begin{aligned}
 &-\big[\delta-M_d\phi(W_ux)-W_d\phi'(W_ux)M_ux\big]^\top\\[-2pt]
 &\hspace{2em}\cdot\big[\mathrm dM_d\,\phi(W_ux)+W_d\phi'(W_ux)\,\mathrm dM_u\,x\big].
\end{aligned}
\end{equation*}
Reading off the coefficient of $\mathrm dM_d$ in the Frobenius inner product gives the negative residual times the hidden activation transposed. For $\mathrm dM_u$, the residual first passes back through $W_d^\top$ and $\phi'(W_ux)^\top$. Adding the derivatives of the penalties, one step $M_d^+=M_d-\gamma\nabla_{M_d}J$ and $M_u^+=M_u-\gamma\nabla_{M_u}J$ gives, with $\beta=1-\gamma\kappa$,
\begin{align}
 M_d^+ &= \beta M_d+\gamma
 \big[\delta-M_d\phi(W_ux)-W_d\phi'(W_ux)M_ux\big]\,\phi(W_ux)^\top ,
 \label{eq:update-d}\\
 M_u^+ &= \beta M_u+\gamma\,\phi'(W_ux)^\top W_d^\top
 \big[\delta-M_d\phi(W_ux)-W_d\phi'(W_ux)M_ux\big]\,x^\top .
 \label{eq:update-u}
\end{align}
Both right-hand sides use the old buffers. If the two proposed contributions together equal $\delta$, the data-dependent write to each buffer vanishes, regardless of how the projections divided that work. Algebraically, the squared error couples the two predictions through their inner product. This coupling is present even in the linearization of Eq.~\eqref{eq:tangent}.

\newpage
\section{Using the output target in AdamW}\label{sec:adam}
Equations~\eqref{eq:update-d}--\eqref{eq:update-u} describe direct descent on a linearized loss in momentum coordinates. The optimizer evaluated below applies the same output target to the \emph{finite} weight displacement from AdamW's preconditioned first moments \cite{adamw}. Here the differentiation variables are trial weight steps. AdamW supplies the map from the corrected moments to the final parameter step.

\paragraph{Form a trial from history.}
Let $G_u,G_d$ be the ordinary full-batch task gradients and $\widehat V_{u,t},\widehat V_{d,t}$ the usual bias-corrected AdamW second moments, updated with $G_u^2,G_d^2$. The parts of the adaptive step supplied by the old first moments are
\begin{equation}
 \Delta W_u^\old=
 \frac{-\eta_u\beta_1M_{u,t-1}}{(1-\beta_1^t)(\sqrt{\widehat V_{u,t}}+\epsilon)},
 \qquad
 \Delta W_d^\old=
 \frac{-\eta_d\beta_1M_{d,t-1}}{(1-\beta_1^t)(\sqrt{\widehat V_{d,t}}+\epsilon)} .
 \label{eq:history}
\end{equation}
AdamW's divisions are elementwise. Replacing $\beta_1M_{u,t-1}$ and $\beta_1M_{d,t-1}$ in these fractions with $(1-\beta_1)G_u$ and $(1-\beta_1)G_d$ gives the fresh-gradient steps $\Delta W_u^\fresh,\Delta W_d^\fresh$. Decoupled weight decay is applied separately.

\paragraph{Differentiate the finite output error.}
On each sampled token, $\delta$ is the backpropagated output gradient with the batch-averaging factor removed. Set $\tau$ to the RMS of Eq.~\eqref{eq:tangent} evaluated at the fresh-gradient steps, divided by the RMS of $\delta$. RMS pools tokens and output coordinates. The implementation floors the denominator and the resulting scale at $10^{-12}$. For a single token take $\ell=\|\Delta y+\tau\delta\|_2^2/(2\tau)$ with the exact $\Delta y$ from Eq.~\eqref{eq:finite}. Holding $\tau$, $\delta$ and the original $y$ fixed gives the common output derivative $\partial\ell/\partial\Delta y=\delta+\Delta y/\tau$. The chain rule gives the two trial gradients
\begin{align}
 \frac{\partial\ell}{\partial\Delta W_d}
 &=\big(\delta+\Delta y/\tau\big)\,
      \phi\big((W_u+\Delta W_u)x\big)^\top ,\label{eq:finite-d}\\
 \frac{\partial\ell}{\partial\Delta W_u}
 &=\phi'\big((W_u+\Delta W_u)x\big)^\top
   (W_d+\Delta W_d)^\top\big(\delta+\Delta y/\tau\big)x^\top .
 \label{eq:finite-u}
\end{align}
At zero trial steps these are the ordinary per-token task gradients. We evaluate each expression at the old-momentum trial in Eq.~\eqref{eq:history}, subtract its value at zero, and average the differences over the same sampled tokens. Denote these corrections by $C_d$ and $C_u$. Subtraction keeps the ordinary gradient in the update exactly once.

\paragraph{Correct the first moments.}
The tested rule writes
\begin{align}
 M_{d,t} &= \beta_1 M_{d,t-1}+(1-\beta_1)(G_d+\alpha_t C_d),\\[-2pt]
 M_{u,t} &= \beta_1 M_{u,t-1}+(1-\beta_1)(G_u+\alpha_t C_u).
\end{align}
In the selected configuration, we take the largest $\alpha_t\in[0,0.03]$ for which the norm of the added AdamW displacement is at most the norm of the fresh-gradient displacement, using the same denominators as Eq.~\eqref{eq:history}. For each norm we take the square root of the sum of the two squared Frobenius norms. AdamW applies the resulting first moments with its usual bias correction and decoupled weight decay. The first step has zero history and uses ordinary AdamW.

\newpage
\section{Fixed-step language-model experiments}\label{sec:confirmation}

We compared AdamW, per-matrix AK in the FFNs, and the finite-displacement
correction to AdamW. The AK baseline uses normalized FFN inputs as keys for
$M_u$ and normalized hidden activations as keys for $M_d$ \cite{ak}.
Both corrections sample the same 128 token positions per step and use
ordinary AdamW outside the FFNs.

\textbf{Training setup.}
We trained two causal Transformers from scratch on one shard of the
FineWeb-Edu \texttt{sample-10BT} subset \cite{fineweb} with a 16,384-token vocabulary. The 9.0M model has six
layers, width 256, and four attention heads. The 97.8M model has twelve
layers, width 768, and twelve heads. Both use pre-layer normalization,
tied input and output embeddings, and bias-free GELU FFNs with hidden
width $4d$. Each run used 28,800 updates of 16 sequences of length 256
(117,964,800 prediction targets). We used BF16 autocast, AdamW coefficients
$(0.9,0.95)$, $\epsilon=10^{-8}$, and weight decay 0.1 on both FFN
matrices. The learning rate warmed up over 60 steps and then followed a
cosine schedule ending at 10\% of its peak.

\textbf{Selecting the optimizer settings.}
For each optimizer and model size we selected the lowest mean validation
negative log-likelihood (NLL) at step 28,800 on the same two development seeds.
AdamW used six combinations of peak learning rate and learning-rate
multiplier for $W_d$. Per-matrix AK and the joint correction each used two
rate settings crossed with three strengths, $\{0.45,0.9,1.5\}$ for AK and
$\{0.01,0.03,0.10\}$ for the joint correction. In order of increasing
model size, AdamW selected peak rates of $10^{-3}$ and $2.89\times10^{-4}$
with a multiplier of 2 for $W_d$. Both corrections selected $10^{-3}$ and
$5.77\times10^{-4}$ with a multiplier of 1. In every case $W_u$ used the
global rate. AK selected 1.5, the largest strength tested, at both sizes.
The joint correction selected 0.03 at both sizes.

\textbf{Test protocol.}
With these settings fixed, we trained on four new seeds at 9.0M and five
at 97.8M. Within each seed, all three methods shared the initialization,
training-window order, and test documents. The test set comprised 1,021
documents held out from training and validation (rows 721904--722924 of
the source shard), yielding 4,690 nonoverlapping windows and 1,200,640
prediction targets. We report test perplexity (PPL) as the exponential of
mean per-token NLL across seeds.

\begin{table}[htbp]
\centering\small
\caption{Test perplexity and paired differences in test NLL at 28,800
updates. Differences are in nats per token with two-sided 95\% paired
$t$ intervals across training seeds, without adjustment for multiple
comparisons. Negative differences favor the joint correction.}
\label{tab:confirmation}
\begin{tabular}{@{}lrr@{}}
\toprule
 & 9.0M (4 seeds) & 97.8M (5 seeds) \\
\midrule
AdamW PPL                 & 70.658 & 47.518 \\
Per-matrix AK PPL         & 69.560 & 46.864 \\
Joint correction PPL      & 69.453 & 46.207 \\
\midrule
Joint minus AdamW & $-0.01719\;[-0.03723,+0.00286]$ & $-0.02798\;[-0.05196,-0.00401]$ \\
Joint minus AK    & $-0.00153\;[-0.01680,+0.01373]$ & $-0.01412\;[-0.02884,+0.00060]$ \\
\bottomrule
\end{tabular}
\end{table}

At 97.8M the correction reduced test PPL by 2.76\% relative to tuned
AdamW (Table~\ref{tab:confirmation}). Its 1.40\% reduction relative to
per-matrix AK had a paired NLL interval that included zero. At 9.0M
both intervals included zero. These results apply to the AdamW
finite-displacement variant, with no separate training endpoint for the
underlying joint momentum rule.

The endpoint comparison measures the complete AdamW modification. How much of its gain comes specifically from sharing the residual across projections remains open.

\clearpage
\section*{Acknowledgments}
The author used OpenAI Codex to assist with implementing the optimizers, running the experiments, and drafting the manuscript.

\begingroup\small
\bibliographystyle{plainnat}
\bibliography{references}
\endgroup
\end{document}